\documentclass{article}
\usepackage[final]{neurips_2024}
\usepackage[utf8]{inputenc}
\usepackage[T1]{fontenc}
\usepackage{amsmath,amssymb,booktabs,tabularx,longtable,array}
\usepackage{graphicx,microtype,enumitem}
\usepackage{tikz,pgfplots}
\usetikzlibrary{arrows.meta,positioning,fit,backgrounds}
\pgfplotsset{compat=1.18}
\usepackage{placeins,float,needspace}
\usepackage[font=small,labelfont=bf,labelsep=colon,justification=raggedright,singlelinecheck=false]{caption}
\usepackage{xurl}
\usepackage{hyperref}
\hypersetup{colorlinks=true,linkcolor=metablue,citecolor=metablue,urlcolor=metablue,
  pdftitle={What Does GPT-6-Astra Score When Nothing Is Tailored to a Benchmark?},pdfauthor={StarVLA Community}}
\definecolor{reportblue}{HTML}{4154CE}
\definecolor{reportteal}{HTML}{008C82}
\definecolor{reportlight}{HTML}{F1F3FA}
\newcommand{\method}{starRoboEval}
\newcommand{\policy}{Native GPT-6-Astra Policy}
\setcitestyle{numbers,square,comma}
\reportdate{November 10, 2026}
\reportprojectpage{\url{https://starvla.github.io/blogs/starRoboEval/}}
\reportrepository{\url{https://github.com/starVLA/starRoboEval}}
\title{What Does GPT-6-Astra Score\\When Nothing Is Tailored to a Benchmark?}
\author{\hyperref[sec:authors]{StarVLA Community}}
\begin{document}
\raggedbottom
\maketitle
\begin{abstract}
When a general-purpose model controls a robot in simulation, its score can reflect the model's decisions, the tools supplied by its harness, and access to simulator state that a physical robot would have to infer from sensors.
We built \method{} to run each benchmark as a service on a separate host.
The agent receives task instructions, camera images and robot state.
The service executes the agent's actions and evaluates success.
We used this interface to test the \policy{} across 14 simulation benchmarks spanning tabletop manipulation, household tasks, whole-body control and navigation.
The policy used the same prompt and decision loop throughout, with no demonstrations or benchmark-specific tuning.
It scored below the published reference on 11 of the 12 benchmarks with a reference result, including 34.5\% versus 99.9\% on LIBERO and 20.0\% versus 68.9\% on RoboDojo.
Navigation was the exception.
On VLN-CE, the policy reached the goal on 314 of 373 routes (84.2\%), compared with a published 83.0\% averaged over three runs on a fixed 100-route subset.
These results provide a baseline for measuring how changes to an agent's harness affect performance under the same benchmark conditions.
\end{abstract}
\section{Introduction}
\label{sec:introduction}

General-purpose models now do much of the reasoning in many robot systems:
they read images, plan, call tools and correct themselves after feedback.
Some write programs, some reuse skills learned from demonstrations, and some
emit robot commands directly~\citep{maniagent,tgl,gptgear,sensenova}. What gets
evaluated, then, is not a model alone but a model plus everything around it,
and a fair evaluation has to pin down what that whole system can see and touch.

Simulation makes this harder than it looks. A simulator's files hold scene
layouts, object poses and success predicates. A real robot would have to work
these out from its cameras. While developing our agent, we watched it
open a layout file before its first action. It was simply using a tool it had
been given, but the episode no longer measured what we meant to measure. A
written rule against this is not enough; the boundary has to be enforced.

Our answer in \method{}, built within the StarVLA community, is to run every
benchmark as a service on a separate machine. The service sends observations
and accepts actions; the simulator and evaluator never leave the benchmark host.
The agent is otherwise free to plan, compute and keep notes in its own
workspace. We expect the same split to carry over to real robots.

The second question is transfer. A prompt or tool tuned after failures on one
benchmark may quietly depend on that benchmark's robot, scene or action space.
We therefore run the \policy{} with a single prompt and decision loop on 14
benchmarks, from tabletop manipulation and household tasks to humanoid control
and navigation, and report native success rates, resource usage and, where
available, published reference results.
\section{Benchmarks as Services}
\label{sec:service}

\method{} has two ends. An evaluation driver on the agent's machine fetches
observations, calls the policy and sends back actions. A service on the
benchmark's machine checks each action, steps the simulator and replies with
the next observation. The transport layer between them only moves messages and
logs; it never makes robot decisions.

\begin{figure}[t]
\centering
\includegraphics[width=\linewidth]{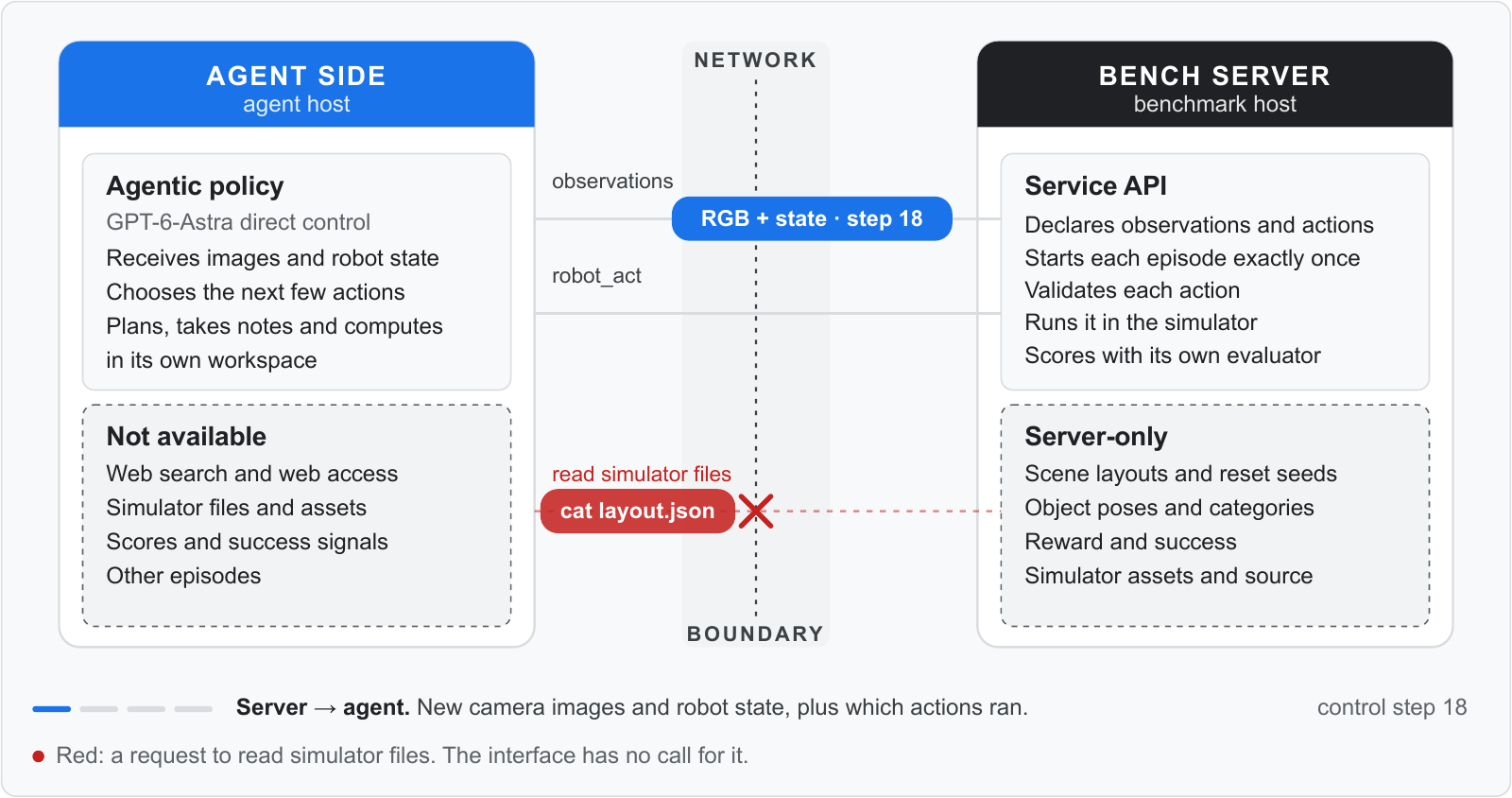}
\caption{Observations and actions pass through the service API. A request for
simulator files is blocked. The model has no network access of its own; only
the trusted driver talks to the service.}
\label{fig:service}
\end{figure}

\subsection{What the agent sees and does}

For each task the service publishes the instruction, the camera images, the
robot state it exposes, and an action specification. Action dimensions, units,
coordinate frames and joint order are those of the original benchmark. After
each action the agent learns whether it was accepted, and why not if it was
rejected. Ground-truth object poses, reset layouts, scoring state and simulator
files stay on the benchmark host.

The driver and the model run with different permissions. Only the driver holds
the credentials to open episodes and collect results, and the simulator and its
assets are never installed where the model runs. The model can therefore use
whatever tools it likes without being able to reach the simulator's internals.

The benchmark adapters stay thin. They convert actions in a fixed way, run the
benchmark's own low-level controller and format observations. They do not pick
grasp targets, plan trajectories or fall back to a scripted policy, and success
is always judged by the benchmark's own evaluator. Swapping in a different agent
changes nothing on the benchmark side.

\subsection{Running an episode}

The driver reads the service description, opens the assigned episode and
receives the first observation. It then repeats observation, decision and action until
the benchmark terminates the episode, the step budget runs out, the policy
decides to stop, or an error occurs. If the policy stops early, the benchmark
still decides whether the task was completed.

Our reference policy may return up to five controls per model call. The driver
sends them one at a time and checks each reply. If the episode ends, the driver
stops. If the episode continues with a new public instruction, the driver
discards any remaining controls and asks the model for a new decision. Other methods are
free to use any chunk length. If the driver cannot tell whether an action was
received, it logs an error rather than resending the action.

Every finished episode leaves a record: outcome, case identity, configuration,
counts of model calls, decisions, controls and physics steps, token usage and
timing where available, and any errors. Videos and full interaction traces are
optional extras; the core record is kept even when they are turned off. We use these
records to report episode outcomes and measured resource usage.
\section{The Reference Policy}
\label{sec:evaluation}

\begin{figure}[t]
\centering
\includegraphics[width=\linewidth]{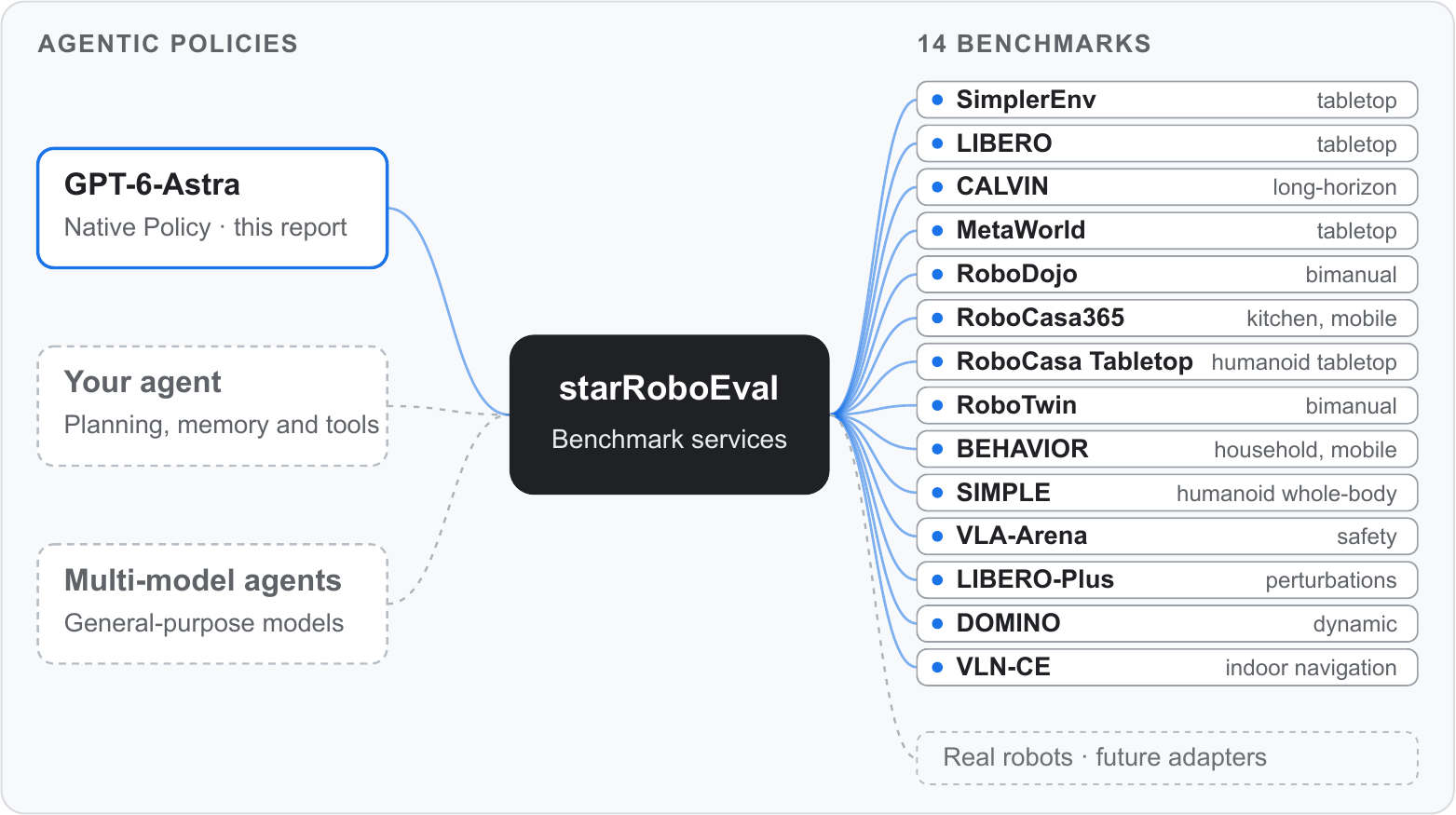}
\caption{starRoboEval connects agent methods to 14 simulation benchmarks.
Blue marks the evaluated reference policy and integrated benchmarks. Dashed
boxes show method and hardware extensions. Each benchmark retains its native
action contract and evaluator.}
\label{fig:overview}
\end{figure}

To see how far a generic agent gets through these services, we use the
\policy{}. At each policy decision it receives the instruction, camera images, robot state
and feedback on its previous actions. A single conversation runs through the
whole episode, so the model can keep notes and change its plan. The prompt and
decision loop are identical on every benchmark, with no demonstrations and no
task-specific hints. The model may calculate and write notes in a local
workspace, but has no web search, no network access from its shell and no
Model Context Protocol (MCP) servers. It chooses the benchmark's native numeric
actions itself, with no model-predictive controller in between.

Figure~\ref{fig:overview} shows how the agent connects to the 14 benchmarks.
Appendix~\ref{app:scenes} shows example scenes, Appendix~\ref{app:scope} lists
the tasks, case counts and success rates, and Appendix~\ref{app:metrics} gives
execution settings and native scores.
\Needspace{12\baselineskip}
\section{Results}
\label{sec:results}

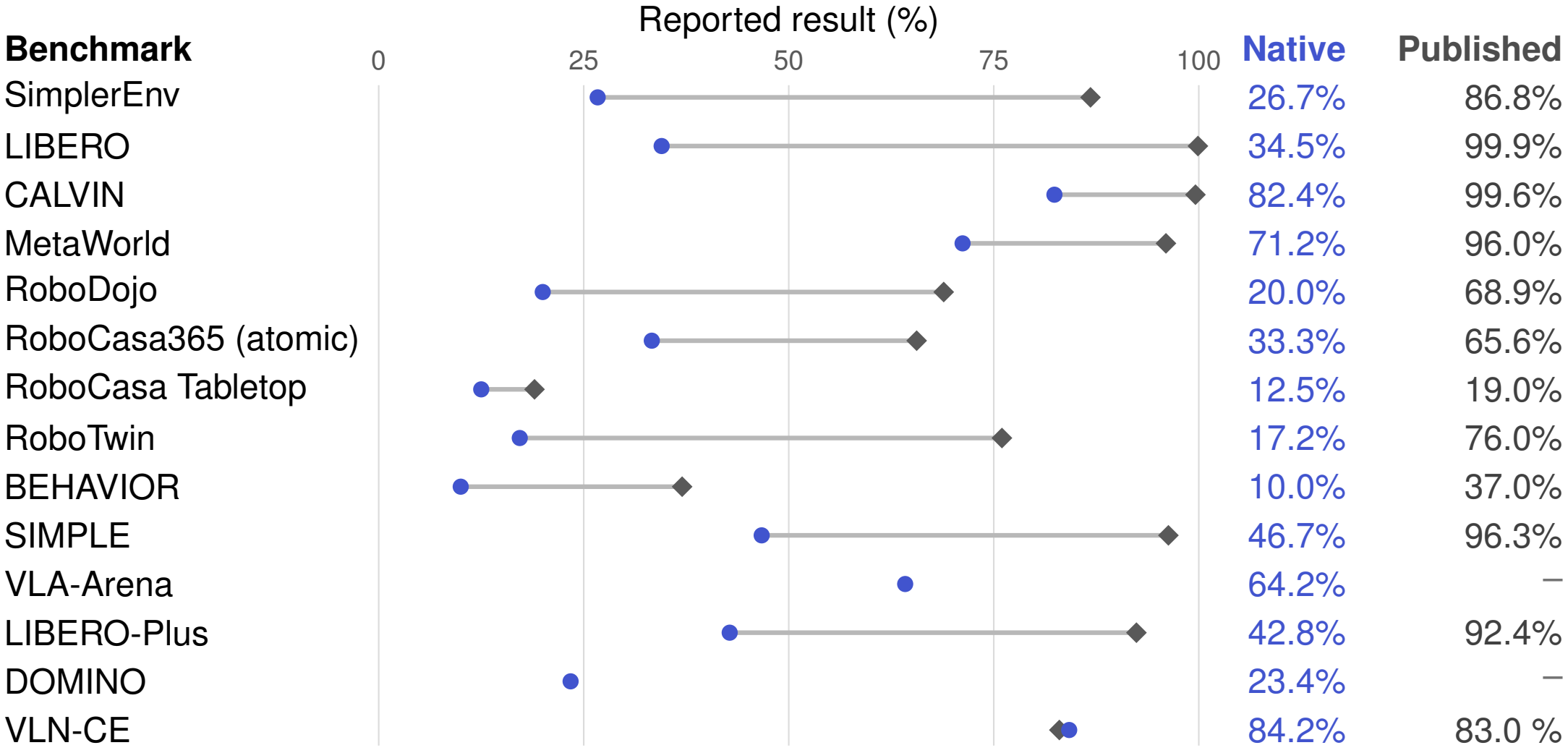
\begin{figure}[t]
\centering
\begin{tikzpicture}[x=1cm,y=.445cm,font=\sffamily\small]
\node[anchor=west,font=\sffamily\bfseries\small] at (0,1.0) {Benchmark};
\node[font=\sffamily\small] at (7.30,1.55) {Reported result (\%)};
\node[anchor=east,font=\sffamily\bfseries\small,text=reportblue] at (12.52,1.0) {Native};
\node[anchor=east,font=\sffamily\bfseries\small,text=black!70] at (14.50,1.0) {Published};
\foreach \x/\labelvalue in {3.55/0,5.425/25,7.30/50,9.175/75,11.05/100} {
  \draw[black!14] (\x,.25) -- (\x,-13.32);
  \node[font=\sffamily\scriptsize,text=black!65] at (\x,.76) {\labelvalue};
}
\foreach \row/\bench/\native/\published in {
  0/SimplerEnv/26.7/86.8,
  -1/LIBERO/34.5/99.9,
  -2/CALVIN/82.4/99.6,
  -3/MetaWorld/71.2/96.0,
  -4/RoboDojo/20.0/68.9,
  -5/RoboCasa365 (atomic)/33.3/65.6,
  -6/RoboCasa Tabletop/12.5/19.0,
  -7/RoboTwin/17.2/76.0,
  -8/BEHAVIOR/10.0/37.0,
  -9/SIMPLE/46.7/96.3,
  -10/VLA-Arena/64.2/-1,
  -11/LIBERO-Plus/42.8/92.4,
  -12/DOMINO/23.4/-1,
  -13/VLN-CE/84.2/83.0
} {
  \node[anchor=west] at (0,\row) {\bench};
  \node[anchor=east,text=reportblue] at (12.52,\row) {\native\%};
  \ifdim\published pt<0pt
    \node[anchor=east,text=black!55] at (14.50,\row) {--};
  \else
    \draw[black!28,line width=1.2pt] ({3.55+.075*\native},\row) -- ({3.55+.075*\published},\row);
    \begin{scope}[shift={({3.55+.075*\published},\row)}]
      \fill[black!65] (0pt,2.7pt) -- (2.7pt,0pt) -- (0pt,-2.7pt) -- (-2.7pt,0pt) -- cycle;
    \end{scope}
    \node[anchor=east,text=black!75] at (14.50,\row) {\published\%};
  \fi
  \fill[reportblue] ({3.55+.075*\native},\row) circle[radius=2.1pt];
}
\end{tikzpicture}
\caption{Native GPT-6-Astra Policy (blue circles) versus published references (gray diamonds). For RoboCasa365 only atomic tasks are compared; the MetaWorld reference counts solved tasks, and the SIMPLE reference covers eight task-level entries.
Evaluated cases are in Appendix~\ref{app:scope} and reference scopes in Appendix~\ref{app:references}.}
\label{fig:results}
\end{figure}

Figure~\ref{fig:results} compares the policy with published results. It trails
the reference on 11 of the 12 benchmarks that have one, usually by a lot. On
LIBERO it completes 69 of 200 episodes (34.5\%), against a published 99.9\%
averaged over four suites~\citep{tgl}. On RoboDojo it succeeds in 42 of 210
episodes (20.0\%), against 68.9\%~\citep{q0preview}. These gaps are not
apples-to-apples: the reference methods differ in observations, use of
demonstrations, action interfaces and task selection. Appendix~\ref{app:references}
spells out the conditions behind each comparison.

\paragraph{Where the policy does well and where it does not.}
Success varies widely across benchmarks (Table~\ref{tab:results} in the appendix). The policy does best on VLN-CE
(84.2\%), CALVIN (82.4\%) and MetaWorld (71.2\%), and worst on BEHAVIOR
(10.0\%), RoboCasa Tabletop (12.5\%) and RoboTwin (17.2\%). On VLN-CE the policy reached the goal on
314 of 373 routes across 11 unseen scenes. The reference averaged 83.0\% over
three runs on a fixed subset of 100 routes from the same split~\citep{minimalnav}.
We report this spread without claiming a cause; the current records do not
separate perception, spatial reasoning and control errors.

\paragraph{Averages hide structure.}
On RoboCasa365 the policy succeeds in 30 of 90 atomic episodes but only 4 of 80
seen composite episodes, while unseen composite episodes reach 23 of 80. Across these groups the policy succeeds in 57 of 250 episodes (22.8\%).
On the atomic tasks, PyRUA-Lean reports 65.6\% for its code execution setting
with the vision-language-action (VLA) policy disabled, compared with 33.3\%
for our policy~\citep{pyrualean}.
Success rate also ignores partial progress. RoboDojo's evaluator scores progress
out of 100, and the policy averages 26.4 points over 209 scored episodes,
alongside its 20.0\% success rate over all 210.

\paragraph{What the model actually does.}
The \href{https://starvla.github.io/blogs/starRoboEval/\#replay}{online replays}
pair one recording per benchmark with the model's stated reasoning and the
actions it sent. In the LIBERO replay, the model first opens the gripper and
makes a small move to work out how the robot's x-axis maps onto the camera
image, then places the bowl on the plate after 34 model calls and 148 control
steps. Appendix~\ref{app:breakdowns} gives per-task results.
\section{What an Evaluation Costs}
\label{sec:cost}

\begin{figure}[t]
\centering
\includegraphics[width=\linewidth]{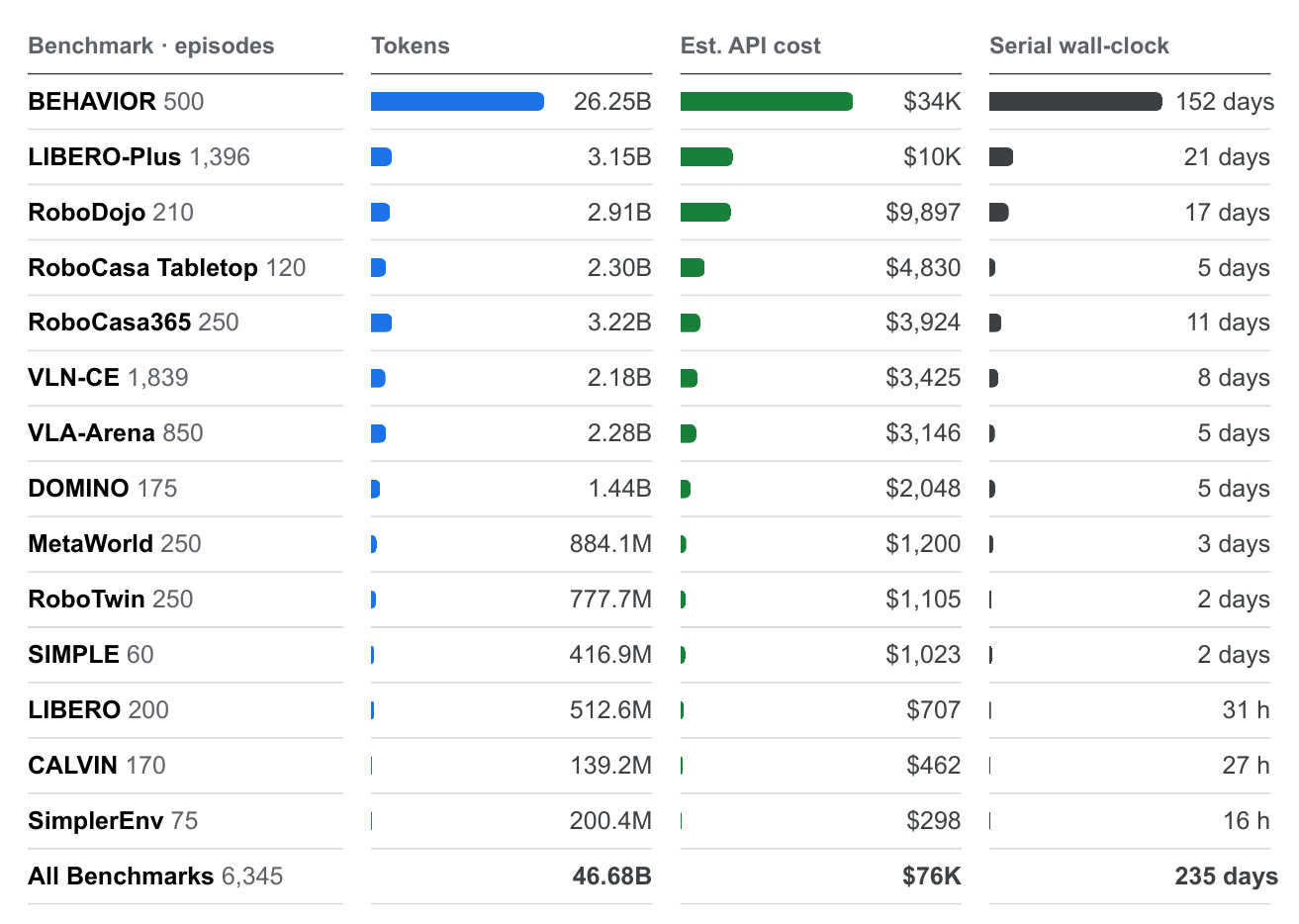}
\caption{Projected evaluation resources, sorted by estimated API cost, with the
planned episode count beside each benchmark. Bars show tokens (blue), cost
(green) and serial run time (gray), each on its own scale. M and B denote
millions and billions of tokens; K denotes thousands of dollars. Usage samples
and pricing are in Appendix~\ref{app:usage}.}
\label{fig:costs}
\end{figure}

Running a frontier model as a robot policy is expensive. We project the cost of
a full evaluation as the average recorded usage per episode times the number of
planned episodes (Figure~\ref{fig:costs}). Most workloads use five episodes per
task; VLN-CE covers all 1,839 validation episodes and LIBERO-Plus covers 1,396
task and perturbation cases.

The same 250 episodes cost about \$1,105 and 56.1 hours on RoboTwin, but about
\$3,924 and 258.3 hours on RoboCasa365. Running episodes in parallel cuts the
wall-clock time but not the bill. Per-episode estimates are in
Table~\ref{tab:planning-costs}.
\Needspace{27\baselineskip}
\section{Discussion and Next Steps}
\label{sec:discussion}

We cannot yet say how much of each gap to the published references comes from
the agent and how much from the evaluation setup. Demonstrations change how an
agent picks actions; a different action interface or step budget changes what
it can achieve in one episode.

Shared services make that question testable. A group can run its agent with and
without, say, a memory module on the same cases and check whether a gain on one
benchmark holds on the others. A method that rewrites its own tools after
failures can be evaluated the same way, as long as its development tasks and
test cases are reported. The service controls access to the simulator; anything
a user or tool hands the method from outside counts as part of the method.

Everything here is in simulation. Moving to a real robot would require an
adapter that reads real sensors, executes the same controls, and checks both
scoring and safety on hardware.
\FloatBarrier
\clearpage
\appendix
\section{Evaluation scope and complete results}
\label{app:scope}

The November 10, 2026 snapshot covers the 14 benchmark selections below.
Layouts, initial states, seeds, and perturbation variants retain their
benchmark-specific meanings. Success rate (SR) uses the displayed case count
for each benchmark. The report keeps these results separate rather than
combining them into one capability score.

\begin{table}[H]
\centering
\caption{Native Policy results. Each row states its evaluation scope and case
denominator. SR denotes success rate.}
\label{tab:results}
\small
\setlength{\tabcolsep}{4pt}
\begin{tabularx}{\linewidth}{@{}l X rr@{}}
\toprule
\textbf{Benchmark} & \textbf{Evaluation scope} & \textbf{Success / cases} & \textbf{SR (\%)} \\
\midrule
SimplerEnv & 15 tasks, 5 seeds each & 20 / 75 & 26.67 \\
LIBERO & 40 tasks, 5 initial states each & 69 / 200 & 34.50 \\
CALVIN & 34 tasks, 5 trials each & 140 / 170 & 82.35 \\
MetaWorld & 50 tasks, 5 trials each & 178 / 250 & 71.20 \\
RoboDojo & 42 tasks, 5 layouts each & 42 / 210 & 20.00 \\
RoboCasa365 & 50 tasks, 5 trials each & 57 / 250 & 22.80 \\
RoboCasa Tabletop & 24 tasks, 2 trials each & 6 / 48 & 12.50 \\
RoboTwin & 50 tasks, 5 trials each & 43 / 250 & 17.20 \\
BEHAVIOR & 6 tasks, 5 cases each & 3 / 30 & 10.00 \\
SIMPLE & 12 tasks, 5 trials each & 28 / 60 & 46.67 \\
VLA-Arena & 170 task-level entries, 5 trials each & 546 / 850 & 64.24 \\
LIBERO-Plus & 40 tasks, 7 perturbation types & 598 / 1,396 & 42.84 \\
DOMINO & 35 tasks, 5 trials each & 41 / 175 & 23.43 \\
VLN-CE & 373 routes, 11 unseen scenes & 314 / 373 & 84.18 \\
\bottomrule
\end{tabularx}
\end{table}

\section{Metrics and execution settings}
\label{app:metrics}

Success rate (SR) is the number of successful cases divided by the displayed
case count. Each benchmark's native evaluator determines success. The following
native scores provide additional information about goal completion and
execution. They retain their original scales.

\begin{table}[H]
\centering
\small
\begin{tabularx}{\linewidth}{@{}l l X@{}}
\toprule
\textbf{Benchmark} & \textbf{Reported value} & \textbf{Meaning and aggregation} \\
\midrule
RoboDojo & 26.4 / 100 & Mean native score over 209 scored cases. \\
BEHAVIOR & $Q=0.2660$ & Goal completion on a 0--1 scale; equal mean of six task means. \\
DOMINO & MS 31.88; RC 33.74 & Manipulation score (MS) and route completion (RC), each on a 0--100 scale; weighted by the 171 completed-case counts. \\
VLN-CE & SPL 0.72 & Success weighted by path length (SPL), on a 0--1 scale. \\
\bottomrule
\end{tabularx}
\caption{Native metrics accompanying task success.}
\label{tab:native-metrics}
\end{table}

The RoboDojo SR denominator includes one selected case with an error, and the
DOMINO denominator includes four. These cases contribute no successes; their
error status remains separate from native failures. Their absent native scores
are excluded from score means. The other case counts follow the selections in
Table~\ref{tab:results}.

Several selections use specific execution settings. CALVIN evaluates 34 tasks
independently with the \texttt{calvin\_debug\_dataset} assets and a 240-control
budget per trial. MetaWorld uses its native 500-control horizon. RoboCasa
Tabletop uses a 1,000-control development budget and two trials per task; the
upstream evaluation example specifies 720 controls and ten trials. RoboCasa365
retains the layouts and execution budgets of its contributing batches. SIMPLE
uses domain-randomization level 0 and averages task success with equal task
weights.

LIBERO-Plus contains 1,396 cases. Its 40 tasks span seven perturbation types,
with five variants for most task-type combinations. Four lighting combinations
have four variants each, reducing the nominal 1,400 cases by four. VLA-Arena's
170 entries identify task-level combinations across levels L0, L1 and L2.
These identities distinguish its 850 cases from 170 distinct task names.

\clearpage
\section{Task scenes across benchmarks}
\label{app:scenes}

Representative scenes from recorded evaluations illustrate the robot tasks
and environments served by each of the 14 integrated benchmarks.

\begin{center}
\includegraphics[width=\linewidth]{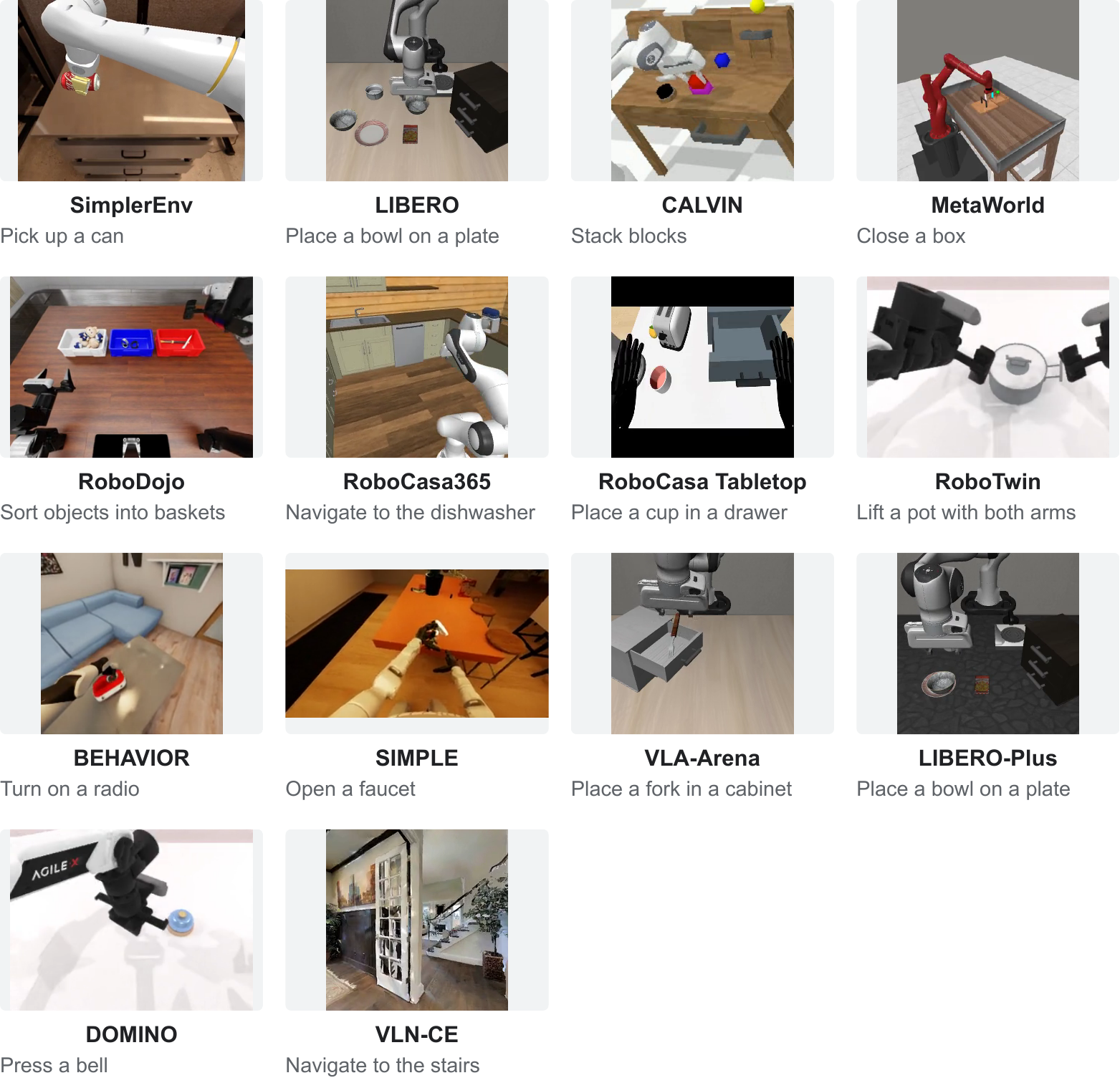}
\end{center}

\clearpage
\section{Detailed benchmark results}
\label{app:breakdowns}

The following tables expand the benchmark totals into task results, task groups,
perturbations, or navigation scenes, following the detail available in the
current result snapshot. Success counts and native scores retain the metric
and denominator definitions in Appendix~\ref{app:metrics}.


\Needspace{10\baselineskip}
\subsection{SimplerEnv}
\label{app:detail-simpler_env}
Fifteen tasks are evaluated at seeds 0--4, yielding 75 cases. Table~\ref{tab:detail-simpler_env} lists every task.

\begingroup
\small
\setlength{\tabcolsep}{4pt}
\renewcommand{\arraystretch}{1.13}
\begin{longtable}{@{}>{\raggedright\arraybackslash}p{0.62\linewidth}rr@{}}
\caption{SimplerEnv per-task results.}\label{tab:detail-simpler_env}\\
\toprule
\textbf{Task} & \textbf{Success / cases} & \textbf{SR (\%)} \\
\midrule
\endfirsthead
\multicolumn{3}{@{}l}{\small\tablename~\thetable\ (continued)}\\
\toprule
\textbf{Task} & \textbf{Success / cases} & \textbf{SR (\%)} \\
\midrule
\endhead
\midrule
\multicolumn{3}{r@{}}{\footnotesize Continued on next page}\\
\endfoot
\bottomrule
\endlastfoot
\addlinespace
\multicolumn{3}{@{}l}{\textbf{Google Robot}}\\*
\addlinespace[2pt]
\nolinkurl{google_robot_pick_horizontal_coke_can} & 1 / 5 & 20.00 \\
\nolinkurl{google_robot_pick_vertical_coke_can} & 2 / 5 & 40.00 \\
\nolinkurl{google_robot_pick_standing_coke_can} & 2 / 5 & 40.00 \\
\nolinkurl{google_robot_move_near_v0} & 0 / 5 & 0.00 \\
\nolinkurl{google_robot_open_top_drawer} & 0 / 5 & 0.00 \\
\nolinkurl{google_robot_open_middle_drawer} & 0 / 5 & 0.00 \\
\nolinkurl{google_robot_open_bottom_drawer} & 0 / 5 & 0.00 \\
\nolinkurl{google_robot_close_top_drawer} & 1 / 5 & 20.00 \\
\nolinkurl{google_robot_close_middle_drawer} & 0 / 5 & 0.00 \\
\nolinkurl{google_robot_close_bottom_drawer} & 1 / 5 & 20.00 \\
\nolinkurl{google_robot_place_apple_in_closed_top_drawer} & 1 / 5 & 20.00 \\
\addlinespace
\multicolumn{3}{@{}l}{\textbf{WidowX}}\\*
\addlinespace[2pt]
\nolinkurl{widowx_spoon_on_towel} & 3 / 5 & 60.00 \\
\nolinkurl{widowx_carrot_on_plate} & 4 / 5 & 80.00 \\
\nolinkurl{widowx_stack_cube} & 3 / 5 & 60.00 \\
\nolinkurl{widowx_put_eggplant_in_basket} & 2 / 5 & 40.00 \\
\midrule
\textbf{Total} & \textbf{20 / 75} & \textbf{26.67} \\
\end{longtable}
\endgroup

\Needspace{10\baselineskip}
\subsection{LIBERO}
\label{app:detail-libero}
Four suites each contain ten tasks, evaluated at five initial states per task. Suite totals and all 40 task results use the same 200 cases.

\begingroup
\small
\setlength{\tabcolsep}{4pt}
\renewcommand{\arraystretch}{1.13}
\begin{longtable}{@{}>{\raggedright\arraybackslash}p{0.62\linewidth}rr@{}}
\caption{LIBERO suite results.}\label{tab:detail-libero-suites}\\
\toprule
\textbf{Suite} & \textbf{Success / cases} & \textbf{SR (\%)} \\
\midrule
\endfirsthead
\multicolumn{3}{@{}l}{\small\tablename~\thetable\ (continued)}\\
\toprule
\textbf{Suite} & \textbf{Success / cases} & \textbf{SR (\%)} \\
\midrule
\endhead
\midrule
\multicolumn{3}{r@{}}{\footnotesize Continued on next page}\\
\endfoot
\bottomrule
\endlastfoot
Spatial & 9 / 50 & 18.00 \\
Object & 25 / 50 & 50.00 \\
Goal & 22 / 50 & 44.00 \\
Long (LIBERO-10) & 13 / 50 & 26.00 \\
\midrule
\textbf{Total} & \textbf{69 / 200} & \textbf{34.50} \\
\end{longtable}
\endgroup

\begingroup
\small
\setlength{\tabcolsep}{4pt}
\renewcommand{\arraystretch}{1.13}
\begin{longtable}{@{}>{\raggedright\arraybackslash}p{0.67\linewidth}rr@{}}
\caption{LIBERO per-task results, grouped by suite.}\label{tab:detail-libero}\\
\toprule
\textbf{Task} & \textbf{Success / cases} & \textbf{SR (\%)} \\
\midrule
\endfirsthead
\multicolumn{3}{@{}l}{\small\tablename~\thetable\ (continued)}\\
\toprule
\textbf{Task} & \textbf{Success / cases} & \textbf{SR (\%)} \\
\midrule
\endhead
\midrule
\multicolumn{3}{r@{}}{\footnotesize Continued on next page}\\
\endfoot
\bottomrule
\endlastfoot
\addlinespace
\multicolumn{3}{@{}l}{\textbf{Spatial}}\\*
\addlinespace[2pt]
\nolinkurl{pick_up_the_black_bowl_between_the_plate_and_the_ramekin_and_place_it_on_the_plate} & 0 / 5 & 0.00 \\
\nolinkurl{pick_up_the_black_bowl_from_table_center_and_place_it_on_the_plate} & 2 / 5 & 40.00 \\
\nolinkurl{pick_up_the_black_bowl_in_the_top_drawer_of_the_wooden_cabinet_and_place_it_on_the_plate} & 0 / 5 & 0.00 \\
\nolinkurl{pick_up_the_black_bowl_next_to_the_cookie_box_and_place_it_on_the_plate} & 2 / 5 & 40.00 \\
\nolinkurl{pick_up_the_black_bowl_next_to_the_plate_and_place_it_on_the_plate} & 1 / 5 & 20.00 \\
\nolinkurl{pick_up_the_black_bowl_next_to_the_ramekin_and_place_it_on_the_plate} & 2 / 5 & 40.00 \\
\nolinkurl{pick_up_the_black_bowl_on_the_cookie_box_and_place_it_on_the_plate} & 1 / 5 & 20.00 \\
\nolinkurl{pick_up_the_black_bowl_on_the_ramekin_and_place_it_on_the_plate} & 0 / 5 & 0.00 \\
\nolinkurl{pick_up_the_black_bowl_on_the_stove_and_place_it_on_the_plate} & 1 / 5 & 20.00 \\
\nolinkurl{pick_up_the_black_bowl_on_the_wooden_cabinet_and_place_it_on_the_plate} & 0 / 5 & 0.00 \\
\addlinespace
\multicolumn{3}{@{}l}{\textbf{Object}}\\*
\addlinespace[2pt]
\nolinkurl{pick_up_the_alphabet_soup_and_place_it_in_the_basket} & 0 / 5 & 0.00 \\
\nolinkurl{pick_up_the_bbq_sauce_and_place_it_in_the_basket} & 0 / 5 & 0.00 \\
\nolinkurl{pick_up_the_butter_and_place_it_in_the_basket} & 4 / 5 & 80.00 \\
\nolinkurl{pick_up_the_chocolate_pudding_and_place_it_in_the_basket} & 5 / 5 & 100.00 \\
\nolinkurl{pick_up_the_cream_cheese_and_place_it_in_the_basket} & 4 / 5 & 80.00 \\
\nolinkurl{pick_up_the_ketchup_and_place_it_in_the_basket} & 1 / 5 & 20.00 \\
\nolinkurl{pick_up_the_milk_and_place_it_in_the_basket} & 2 / 5 & 40.00 \\
\nolinkurl{pick_up_the_orange_juice_and_place_it_in_the_basket} & 2 / 5 & 40.00 \\
\nolinkurl{pick_up_the_salad_dressing_and_place_it_in_the_basket} & 3 / 5 & 60.00 \\
\nolinkurl{pick_up_the_tomato_sauce_and_place_it_in_the_basket} & 4 / 5 & 80.00 \\
\addlinespace
\multicolumn{3}{@{}l}{\textbf{Goal}}\\*
\addlinespace[2pt]
\nolinkurl{open_the_middle_drawer_of_the_cabinet} & 5 / 5 & 100.00 \\
\nolinkurl{open_the_top_drawer_and_put_the_bowl_inside} & 0 / 5 & 0.00 \\
\nolinkurl{push_the_plate_to_the_front_of_the_stove} & 0 / 5 & 0.00 \\
\nolinkurl{put_the_bowl_on_the_plate} & 2 / 5 & 40.00 \\
\nolinkurl{put_the_bowl_on_the_stove} & 4 / 5 & 80.00 \\
\nolinkurl{put_the_bowl_on_top_of_the_cabinet} & 3 / 5 & 60.00 \\
\nolinkurl{put_the_cream_cheese_in_the_bowl} & 3 / 5 & 60.00 \\
\nolinkurl{put_the_wine_bottle_on_the_rack} & 1 / 5 & 20.00 \\
\nolinkurl{put_the_wine_bottle_on_top_of_the_cabinet} & 0 / 5 & 0.00 \\
\nolinkurl{turn_on_the_stove} & 4 / 5 & 80.00 \\
\addlinespace
\multicolumn{3}{@{}l}{\textbf{Long (LIBERO-10)}}\\*
\addlinespace[2pt]
\nolinkurl{KITCHEN_SCENE3_turn_on_the_stove_and_put_the_moka_pot_on_it} & 1 / 5 & 20.00 \\
\nolinkurl{KITCHEN_SCENE4_put_the_black_bowl_in_the_bottom_drawer_of_the_cabinet_and_close_it} & 1 / 5 & 20.00 \\
\nolinkurl{KITCHEN_SCENE6_put_the_yellow_and_white_mug_in_the_microwave_and_close_it} & 0 / 5 & 0.00 \\
\nolinkurl{KITCHEN_SCENE8_put_both_moka_pots_on_the_stove} & 0 / 5 & 0.00 \\
\nolinkurl{LIVING_ROOM_SCENE1_put_both_the_alphabet_soup_and_the_cream_cheese_box_in_the_basket} & 3 / 5 & 60.00 \\
\nolinkurl{LIVING_ROOM_SCENE2_put_both_the_alphabet_soup_and_the_tomato_sauce_in_the_basket} & 3 / 5 & 60.00 \\
\nolinkurl{LIVING_ROOM_SCENE2_put_both_the_cream_cheese_box_and_the_butter_in_the_basket} & 5 / 5 & 100.00 \\
\nolinkurl{LIVING_ROOM_SCENE5_put_the_white_mug_on_the_left_plate_and_put_the_yellow_and_white_mug_on_the_right_plate} & 0 / 5 & 0.00 \\
\nolinkurl{LIVING_ROOM_SCENE6_put_the_white_mug_on_the_plate_and_put_the_chocolate_pudding_to_the_right_of_the_plate} & 0 / 5 & 0.00 \\
\nolinkurl{STUDY_SCENE1_pick_up_the_book_and_place_it_in_the_back_compartment_of_the_caddy} & 0 / 5 & 0.00 \\
\midrule
\textbf{Total} & \textbf{69 / 200} & \textbf{34.50} \\
\end{longtable}
\endgroup

\Needspace{10\baselineskip}
\subsection{CALVIN}
\label{app:detail-calvin}
The 34 independent tasks have five trials each, with 240 control steps per trial. The reported breakdown groups these tasks into nine task families.

\begingroup
\small
\setlength{\tabcolsep}{4pt}
\renewcommand{\arraystretch}{1.13}
\begin{longtable}{@{}>{\raggedright\arraybackslash}p{0.62\linewidth}rr@{}}
\caption{CALVIN results by task family.}\label{tab:detail-calvin}\\
\toprule
\textbf{Task family} & \textbf{Success / cases} & \textbf{SR (\%)} \\
\midrule
\endfirsthead
\multicolumn{3}{@{}l}{\small\tablename~\thetable\ (continued)}\\
\toprule
\textbf{Task family} & \textbf{Success / cases} & \textbf{SR (\%)} \\
\midrule
\endhead
\midrule
\multicolumn{3}{r@{}}{\footnotesize Continued on next page}\\
\endfoot
\bottomrule
\endlastfoot
Lift block & 41 / 45 & 91.11 \\
Push block & 23 / 30 & 76.67 \\
Rotate block & 20 / 30 & 66.67 \\
Open / close drawer & 10 / 10 & 100.00 \\
Move slider left / right & 10 / 10 & 100.00 \\
Turn LED on / off & 10 / 10 & 100.00 \\
Turn lightbulb on / off & 5 / 10 & 50.00 \\
Place / push into drawer or slider & 14 / 15 & 93.33 \\
Stack / unstack & 7 / 10 & 70.00 \\
\midrule
\textbf{Total} & \textbf{140 / 170} & \textbf{82.35} \\
\end{longtable}
\endgroup

\Needspace{10\baselineskip}
\subsection{MetaWorld}
\label{app:detail-metaworld}
Fifty tasks have five trials each under the native 500-control horizon. The difficulty groups follow \href{https://arxiv.org/abs/2206.14244}{Seo et al. (2022), Masked World Models for Visual Control}.

\begingroup
\small
\setlength{\tabcolsep}{4pt}
\renewcommand{\arraystretch}{1.13}
\begin{longtable}{@{}>{\raggedright\arraybackslash}p{0.62\linewidth}rr@{}}
\caption{MetaWorld results by difficulty group.}\label{tab:detail-metaworld}\\
\toprule
\textbf{Difficulty} & \textbf{Success / cases} & \textbf{SR (\%)} \\
\midrule
\endfirsthead
\multicolumn{3}{@{}l}{\small\tablename~\thetable\ (continued)}\\
\toprule
\textbf{Difficulty} & \textbf{Success / cases} & \textbf{SR (\%)} \\
\midrule
\endhead
\midrule
\multicolumn{3}{r@{}}{\footnotesize Continued on next page}\\
\endfoot
\bottomrule
\endlastfoot
Easy & 102 / 140 & 72.86 \\
Medium & 43 / 55 & 78.18 \\
Hard & 14 / 30 & 46.67 \\
Very hard & 19 / 25 & 76.00 \\
\midrule
\textbf{Total} & \textbf{178 / 250} & \textbf{71.20} \\
\end{longtable}
\endgroup

\Needspace{10\baselineskip}
\subsection{RoboDojo}
\label{app:detail-robodojo}
The selection contains 42 tasks and five layouts per task. Mean native scores use a 0--100 scale and 209 scored cases, while success rates use all 210 selected cases.

\begingroup
\small
\setlength{\tabcolsep}{4pt}
\renewcommand{\arraystretch}{1.13}
\begin{longtable}{@{}>{\raggedright\arraybackslash}p{0.49\linewidth}rrr@{}}
\caption{RoboDojo per-task success and mean native score.}\label{tab:detail-robodojo}\\
\toprule
\textbf{Task} & \textbf{Success / cases} & \textbf{SR (\%)} & \textbf{Mean score} \\
\midrule
\endfirsthead
\multicolumn{4}{@{}l}{\small\tablename~\thetable\ (continued)}\\
\toprule
\textbf{Task} & \textbf{Success / cases} & \textbf{SR (\%)} & \textbf{Mean score} \\
\midrule
\endhead
\midrule
\multicolumn{4}{r@{}}{\footnotesize Continued on next page}\\
\endfoot
\bottomrule
\endlastfoot
\nolinkurl{match_and_pick_from_conveyor} & 5 / 5 & 100.00 & 100.0 \\
\nolinkurl{general_pickup} & 4 / 5 & 80.00 & 80.0 \\
\nolinkurl{align_blocks} & 4 / 5 & 80.00 & 80.0 \\
\nolinkurl{stack_blocks} & 3 / 5 & 60.00 & 66.0 \\
\nolinkurl{stack_blocks_by_language} & 3 / 5 & 60.00 & 60.0 \\
\nolinkurl{classify_objects_by_language} & 3 / 5 & 60.00 & 64.0 \\
\nolinkurl{stack_bowls} & 3 / 5 & 60.00 & 63.0 \\
\nolinkurl{swap_T} & 2 / 5 & 40.00 & 40.0 \\
\nolinkurl{cover_blocks} & 2 / 5 & 40.00 & 44.0 \\
\nolinkurl{solve_equation} & 2 / 5 & 40.00 & 40.0 \\
\nolinkurl{arrange_largest_number} & 2 / 5 & 40.00 & 54.0 \\
\nolinkurl{fold_clothes} & 2 / 5 & 40.00 & 48.0 \\
\nolinkurl{pick_from_conveyor_by_image} & 1 / 5 & 20.00 & 20.0 \\
\nolinkurl{play_Xylophone} & 1 / 5 & 20.00 & 20.0 \\
\nolinkurl{put_bottles_into_dustbin} & 2 / 5 & 40.00 & 52.0 \\
\nolinkurl{fasten_screws} & 1 / 5 & 20.00 & 44.0 \\
\nolinkurl{pour_balls_into_vase} & 1 / 5 & 20.00 & 20.0 \\
\nolinkurl{classify_objects} & 1 / 5 & 20.00 & 36.0 \\
\nolinkurl{build_tower} & 0 / 5 & 0.00 & 6.0 \\
\nolinkurl{deposit_coin} & 0 / 5 & 0.00 & 4.0 \\
\nolinkurl{fill_egg_holder} & 0 / 5 & 0.00 & 5.0 \\
\nolinkurl{fill_pen_holder} & 0 / 5 & 0.00 & 15.0 \\
\nolinkurl{hang_mugs} & 0 / 5 & 0.00 & 3.0 \\
\nolinkurl{imitate_sorting_sequence} & 0 / 5 & 0.00 & 12.0 \\
\nolinkurl{insert_key} & 0 / 5 & 0.00 & 15.0 \\
\nolinkurl{insert_tubes} & 0 / 5 & 0.00 & 0.0 \\
\nolinkurl{make_kong} & 0 / 5 & 0.00 & 0.0 \\
\nolinkurl{make_toast} & 0 / 5 & 0.00 & 0.0 \\
\nolinkurl{organize_table} & 0 / 5 & 0.00 & 25.0 \\
\nolinkurl{pack_objects_into_box} & 0 / 5 & 0.00 & 9.0 \\
\nolinkurl{play_stacking_toy} & 0 / 5 & 0.00 & 0.0 \\
\nolinkurl{play_tic_tac_toe} & 0 / 5 & 0.00 & 75.0 \\
\nolinkurl{plug_in_charger} & 0 / 5 & 0.00 & 0.0 \\
\nolinkurl{pour_by_language} & 0 / 5 & 0.00 & 0.0 \\
\nolinkurl{pour_liquid_into_cup} & 0 / 5 & 0.00 & 0.0 \\
\nolinkurl{press_by_number} & 0 / 5 & 0.00 & 0.0 \\
\nolinkurl{push_T} & 0 / 5 & 0.00 & 0.0 \\
\nolinkurl{sort_nesting_dolls_by_size} & 0 / 5 & 0.00 & 0.0 \\
\nolinkurl{store_laptop_and_headphones} & 0 / 5 & 0.00 & 4.0 \\
\nolinkurl{store_tools_in_toolbox} & 0 / 5 & 0.00 & 0.0 \\
\nolinkurl{swap_blocks} & 0 / 5 & 0.00 & 0.0 \\
\nolinkurl{sweep_blocks} & 0 / 5 & 0.00 & 0.0 \\
\midrule
\textbf{Total} & \textbf{42 / 210} & \textbf{20.00} & \textbf{26.4} \\
\end{longtable}
\endgroup

\Needspace{10\baselineskip}
\subsection{RoboCasa365}
\label{app:detail-robocasa365}
The 50 tasks comprise 18 atomic tasks, 16 seen composite tasks, and 16 unseen composite tasks. Each task has five trials.

\begingroup
\small
\setlength{\tabcolsep}{4pt}
\renewcommand{\arraystretch}{1.13}
\begin{longtable}{@{}>{\raggedright\arraybackslash}p{0.62\linewidth}rr@{}}
\caption{RoboCasa365 task-group results.}\label{tab:detail-robocasa365-groups}\\
\toprule
\textbf{Task group} & \textbf{Success / cases} & \textbf{SR (\%)} \\
\midrule
\endfirsthead
\multicolumn{3}{@{}l}{\small\tablename~\thetable\ (continued)}\\
\toprule
\textbf{Task group} & \textbf{Success / cases} & \textbf{SR (\%)} \\
\midrule
\endhead
\midrule
\multicolumn{3}{r@{}}{\footnotesize Continued on next page}\\
\endfoot
\bottomrule
\endlastfoot
Atomic (seen) & 30 / 90 & 33.33 \\
Composite (seen) & 4 / 80 & 5.00 \\
Composite (unseen) & 23 / 80 & 28.75 \\
\midrule
\textbf{Total} & \textbf{57 / 250} & \textbf{22.80} \\
\end{longtable}
\endgroup

\begingroup
\small
\setlength{\tabcolsep}{4pt}
\renewcommand{\arraystretch}{1.13}
\begin{longtable}{@{}>{\raggedright\arraybackslash}p{0.62\linewidth}rr@{}}
\caption{RoboCasa365 per-task results.}\label{tab:detail-robocasa365}\\
\toprule
\textbf{Task} & \textbf{Success / cases} & \textbf{SR (\%)} \\
\midrule
\endfirsthead
\multicolumn{3}{@{}l}{\small\tablename~\thetable\ (continued)}\\
\toprule
\textbf{Task} & \textbf{Success / cases} & \textbf{SR (\%)} \\
\midrule
\endhead
\midrule
\multicolumn{3}{r@{}}{\footnotesize Continued on next page}\\
\endfoot
\bottomrule
\endlastfoot
\addlinespace
\multicolumn{3}{@{}l}{\textbf{Atomic (seen)}}\\*
\addlinespace[2pt]
\nolinkurl{CloseBlenderLid} & 0 / 5 & 0.00 \\
\nolinkurl{CloseFridge} & 5 / 5 & 100.00 \\
\nolinkurl{CloseToasterOvenDoor} & 2 / 5 & 40.00 \\
\nolinkurl{CoffeeSetupMug} & 0 / 5 & 0.00 \\
\nolinkurl{NavigateKitchen} & 5 / 5 & 100.00 \\
\nolinkurl{OpenCabinet} & 5 / 5 & 100.00 \\
\nolinkurl{OpenDrawer} & 0 / 5 & 0.00 \\
\nolinkurl{OpenStandMixerHead} & 2 / 5 & 40.00 \\
\nolinkurl{PickPlaceCounterToCabinet} & 2 / 5 & 40.00 \\
\nolinkurl{PickPlaceCounterToStove} & 1 / 5 & 20.00 \\
\nolinkurl{PickPlaceDrawerToCounter} & 0 / 5 & 0.00 \\
\nolinkurl{PickPlaceSinkToCounter} & 2 / 5 & 40.00 \\
\nolinkurl{PickPlaceToasterToCounter} & 1 / 5 & 20.00 \\
\nolinkurl{SlideDishwasherRack} & 2 / 5 & 40.00 \\
\nolinkurl{TurnOffStove} & 0 / 5 & 0.00 \\
\nolinkurl{TurnOnElectricKettle} & 0 / 5 & 0.00 \\
\nolinkurl{TurnOnMicrowave} & 3 / 5 & 60.00 \\
\nolinkurl{TurnOnSinkFaucet} & 0 / 5 & 0.00 \\
\addlinespace
\multicolumn{3}{@{}l}{\textbf{Composite (seen)}}\\*
\addlinespace[2pt]
\nolinkurl{DeliverStraw} & 0 / 5 & 0.00 \\
\nolinkurl{GetToastedBread} & 0 / 5 & 0.00 \\
\nolinkurl{KettleBoiling} & 1 / 5 & 20.00 \\
\nolinkurl{LoadDishwasher} & 0 / 5 & 0.00 \\
\nolinkurl{PackIdenticalLunches} & 0 / 5 & 0.00 \\
\nolinkurl{PreSoakPan} & 0 / 5 & 0.00 \\
\nolinkurl{PrepareCoffee} & 1 / 5 & 20.00 \\
\nolinkurl{RinseSinkBasin} & 0 / 5 & 0.00 \\
\nolinkurl{ScrubCuttingBoard} & 1 / 5 & 20.00 \\
\nolinkurl{SearingMeat} & 0 / 5 & 0.00 \\
\nolinkurl{SetUpCuttingStation} & 0 / 5 & 0.00 \\
\nolinkurl{StackBowlsCabinet} & 0 / 5 & 0.00 \\
\nolinkurl{SteamInMicrowave} & 0 / 5 & 0.00 \\
\nolinkurl{StirVegetables} & 1 / 5 & 20.00 \\
\nolinkurl{StoreLeftoversInBowl} & 0 / 5 & 0.00 \\
\nolinkurl{WashLettuce} & 0 / 5 & 0.00 \\
\addlinespace
\multicolumn{3}{@{}l}{\textbf{Composite (unseen)}}\\*
\addlinespace[2pt]
\nolinkurl{ArrangeBreadBasket} & 5 / 5 & 100.00 \\
\nolinkurl{ArrangeTea} & 1 / 5 & 20.00 \\
\nolinkurl{BreadSelection} & 2 / 5 & 40.00 \\
\nolinkurl{CategorizeCondiments} & 3 / 5 & 60.00 \\
\nolinkurl{CuttingToolSelection} & 0 / 5 & 0.00 \\
\nolinkurl{GarnishPancake} & 2 / 5 & 40.00 \\
\nolinkurl{GatherTableware} & 1 / 5 & 20.00 \\
\nolinkurl{HeatKebabSandwich} & 0 / 5 & 0.00 \\
\nolinkurl{MakeIceLemonade} & 0 / 5 & 0.00 \\
\nolinkurl{PanTransfer} & 2 / 5 & 40.00 \\
\nolinkurl{PortionHotDogs} & 4 / 5 & 80.00 \\
\nolinkurl{RecycleBottlesByType} & 2 / 5 & 40.00 \\
\nolinkurl{SeparateFreezerRack} & 0 / 5 & 0.00 \\
\nolinkurl{WaffleReheat} & 1 / 5 & 20.00 \\
\nolinkurl{WashFruitColander} & 0 / 5 & 0.00 \\
\nolinkurl{WeighIngredients} & 0 / 5 & 0.00 \\
\midrule
\textbf{Total} & \textbf{57 / 250} & \textbf{22.80} \\
\end{longtable}
\endgroup

\Needspace{10\baselineskip}
\subsection{RoboCasa Tabletop}
\label{app:detail-robocasa-tabletop}
Twenty-four tasks were evaluated twice with a 1,000-control budget per case. Group rows summarize the tasks listed beneath them.

\begingroup
\small
\setlength{\tabcolsep}{4pt}
\renewcommand{\arraystretch}{1.12}
\begin{longtable}{@{}>{\raggedright\arraybackslash}p{0.68\linewidth}>{\raggedleft\arraybackslash}p{0.18\linewidth}>{\raggedleft\arraybackslash}p{0.10\linewidth}@{}}
\caption{RoboCasa Tabletop task results.}\label{tab:detail-robocasa-tabletop}\\
\toprule
\textbf{Task} & \textbf{Success / cases} & \textbf{SR (\%)} \\
\midrule
\endfirsthead
\multicolumn{3}{@{}l}{\small RoboCasa Tabletop task results. (continued)}\\
\toprule
\textbf{Task} & \textbf{Success / cases} & \textbf{SR (\%)} \\
\midrule
\endhead
\midrule
\multicolumn{3}{r@{}}{\footnotesize Continued on next page}\\
\endfoot
\bottomrule
\endlastfoot
\addlinespace[3pt]
\textbf{Pick, place and close} & \textbf{1 / 12} & \textbf{8.33} \\*
\mbox{\nolinkurl{PnPCupToDrawerClose}} & 0 / 2 & 0.00 \\
\mbox{\nolinkurl{PnPPotatoToMicrowaveClose}} & 0 / 2 & 0.00 \\
\mbox{\nolinkurl{PnPMilkToMicrowaveClose}} & 0 / 2 & 0.00 \\
\mbox{\nolinkurl{PnPBottleToCabinetClose}} & 0 / 2 & 0.00 \\
\mbox{\nolinkurl{PnPWineToCabinetClose}} & 1 / 2 & 50.00 \\
\mbox{\nolinkurl{PnPCanToDrawerClose}} & 0 / 2 & 0.00 \\
\addlinespace[3pt]
\textbf{From cutting board} & \textbf{2 / 10} & \textbf{20.00} \\*
\mbox{\nolinkurl{PosttrainPnPNovelFromCuttingboardToBasketSplitA}} & 0 / 2 & 0.00 \\
\mbox{\nolinkurl{PosttrainPnPNovelFromCuttingboardToCardboardboxSplitA}} & 1 / 2 & 50.00 \\
\mbox{\nolinkurl{PosttrainPnPNovelFromCuttingboardToPanSplitA}} & 1 / 2 & 50.00 \\
\mbox{\nolinkurl{PosttrainPnPNovelFromCuttingboardToPotSplitA}} & 0 / 2 & 0.00 \\
\mbox{\nolinkurl{PosttrainPnPNovelFromCuttingboardToTieredbasketSplitA}} & 0 / 2 & 0.00 \\
\addlinespace[3pt]
\textbf{From placemat} & \textbf{1 / 8} & \textbf{12.50} \\*
\mbox{\nolinkurl{PosttrainPnPNovelFromPlacematToBasketSplitA}} & 0 / 2 & 0.00 \\
\mbox{\nolinkurl{PosttrainPnPNovelFromPlacematToBowlSplitA}} & 1 / 2 & 50.00 \\
\mbox{\nolinkurl{PosttrainPnPNovelFromPlacematToPlateSplitA}} & 0 / 2 & 0.00 \\
\mbox{\nolinkurl{PosttrainPnPNovelFromPlacematToTieredshelfSplitA}} & 0 / 2 & 0.00 \\
\addlinespace[3pt]
\textbf{From plate} & \textbf{2 / 8} & \textbf{25.00} \\*
\mbox{\nolinkurl{PosttrainPnPNovelFromPlateToBowlSplitA}} & 0 / 2 & 0.00 \\
\mbox{\nolinkurl{PosttrainPnPNovelFromPlateToCardboardboxSplitA}} & 1 / 2 & 50.00 \\
\mbox{\nolinkurl{PosttrainPnPNovelFromPlateToPanSplitA}} & 1 / 2 & 50.00 \\
\mbox{\nolinkurl{PosttrainPnPNovelFromPlateToPlateSplitA}} & 0 / 2 & 0.00 \\
\addlinespace[3pt]
\textbf{From tray} & \textbf{0 / 10} & \textbf{0.00} \\*
\mbox{\nolinkurl{PosttrainPnPNovelFromTrayToCardboardboxSplitA}} & 0 / 2 & 0.00 \\
\mbox{\nolinkurl{PosttrainPnPNovelFromTrayToPlateSplitA}} & 0 / 2 & 0.00 \\
\mbox{\nolinkurl{PosttrainPnPNovelFromTrayToPotSplitA}} & 0 / 2 & 0.00 \\
\mbox{\nolinkurl{PosttrainPnPNovelFromTrayToTieredbasketSplitA}} & 0 / 2 & 0.00 \\
\mbox{\nolinkurl{PosttrainPnPNovelFromTrayToTieredshelfSplitA}} & 0 / 2 & 0.00 \\
\midrule
\textbf{Total} & \textbf{6 / 48} & \textbf{12.50} \\
\end{longtable}
\endgroup

\Needspace{10\baselineskip}
\subsection{RoboTwin}
\label{app:detail-robotwin}
Fifty native tasks were evaluated with five trials each in clean scenes (\texttt{demo\_clean}).

\begingroup
\small
\setlength{\tabcolsep}{4pt}
\renewcommand{\arraystretch}{1.12}
\begin{longtable}{@{}>{\raggedright\arraybackslash}p{0.57\linewidth}>{\raggedleft\arraybackslash}p{0.22\linewidth}>{\raggedleft\arraybackslash}p{0.13\linewidth}@{}}
\caption{RoboTwin task results.}\label{tab:detail-robotwin}\\
\toprule
\textbf{Task} & \textbf{Success / cases} & \textbf{SR (\%)} \\
\midrule
\endfirsthead
\multicolumn{3}{@{}l}{\small RoboTwin task results. (continued)}\\
\toprule
\textbf{Task} & \textbf{Success / cases} & \textbf{SR (\%)} \\
\midrule
\endhead
\midrule
\multicolumn{3}{r@{}}{\footnotesize Continued on next page}\\
\endfoot
\bottomrule
\endlastfoot
\nolinkurl{adjust_bottle} & 0 / 5 & 0.00 \\
\nolinkurl{beat_block_hammer} & 1 / 5 & 20.00 \\
\nolinkurl{blocks_ranking_rgb} & 1 / 5 & 20.00 \\
\nolinkurl{blocks_ranking_size} & 2 / 5 & 40.00 \\
\nolinkurl{click_alarmclock} & 5 / 5 & 100.00 \\
\nolinkurl{click_bell} & 5 / 5 & 100.00 \\
\nolinkurl{dump_bin_bigbin} & 0 / 5 & 0.00 \\
\nolinkurl{grab_roller} & 1 / 5 & 20.00 \\
\nolinkurl{handover_block} & 0 / 5 & 0.00 \\
\nolinkurl{handover_mic} & 0 / 5 & 0.00 \\
\nolinkurl{hanging_mug} & 0 / 5 & 0.00 \\
\nolinkurl{lift_pot} & 0 / 5 & 0.00 \\
\nolinkurl{move_can_pot} & 0 / 5 & 0.00 \\
\nolinkurl{move_pillbottle_pad} & 0 / 5 & 0.00 \\
\nolinkurl{move_playingcard_away} & 1 / 5 & 20.00 \\
\nolinkurl{move_stapler_pad} & 0 / 5 & 0.00 \\
\nolinkurl{open_laptop} & 0 / 5 & 0.00 \\
\nolinkurl{open_microwave} & 0 / 5 & 0.00 \\
\nolinkurl{pick_diverse_bottles} & 0 / 5 & 0.00 \\
\nolinkurl{pick_dual_bottles} & 0 / 5 & 0.00 \\
\nolinkurl{place_a2b_left} & 1 / 5 & 20.00 \\
\nolinkurl{place_a2b_right} & 0 / 5 & 0.00 \\
\nolinkurl{place_bread_basket} & 0 / 5 & 0.00 \\
\nolinkurl{place_bread_skillet} & 0 / 5 & 0.00 \\
\nolinkurl{place_burger_fries} & 2 / 5 & 40.00 \\
\nolinkurl{place_can_basket} & 0 / 5 & 0.00 \\
\nolinkurl{place_cans_plasticbox} & 0 / 5 & 0.00 \\
\nolinkurl{place_container_plate} & 2 / 5 & 40.00 \\
\nolinkurl{place_dual_shoes} & 0 / 5 & 0.00 \\
\nolinkurl{place_empty_cup} & 0 / 5 & 0.00 \\
\nolinkurl{place_fan} & 0 / 5 & 0.00 \\
\nolinkurl{place_mouse_pad} & 2 / 5 & 40.00 \\
\nolinkurl{place_object_basket} & 1 / 5 & 20.00 \\
\nolinkurl{place_object_scale} & 0 / 5 & 0.00 \\
\nolinkurl{place_object_stand} & 0 / 5 & 0.00 \\
\nolinkurl{place_phone_stand} & 0 / 5 & 0.00 \\
\nolinkurl{place_shoe} & 2 / 5 & 40.00 \\
\nolinkurl{press_stapler} & 5 / 5 & 100.00 \\
\nolinkurl{put_bottles_dustbin} & 0 / 5 & 0.00 \\
\nolinkurl{put_object_cabinet} & 0 / 5 & 0.00 \\
\nolinkurl{rotate_qrcode} & 0 / 5 & 0.00 \\
\nolinkurl{scan_object} & 0 / 5 & 0.00 \\
\nolinkurl{shake_bottle} & 2 / 5 & 40.00 \\
\nolinkurl{shake_bottle_horizontally} & 3 / 5 & 60.00 \\
\nolinkurl{stack_blocks_three} & 0 / 5 & 0.00 \\
\nolinkurl{stack_blocks_two} & 1 / 5 & 20.00 \\
\nolinkurl{stack_bowls_three} & 0 / 5 & 0.00 \\
\nolinkurl{stack_bowls_two} & 2 / 5 & 40.00 \\
\nolinkurl{stamp_seal} & 0 / 5 & 0.00 \\
\nolinkurl{turn_switch} & 4 / 5 & 80.00 \\
\midrule
\textbf{Total} & \textbf{43 / 250} & \textbf{17.20} \\
\end{longtable}
\endgroup

\Needspace{10\baselineskip}
\subsection{BEHAVIOR}
\label{app:detail-behavior}
Six household tasks were evaluated with five cases each. Q-score measures goal completion on a 0--1 scale; overall Q averages the six task means equally.

\begingroup
\small
\setlength{\tabcolsep}{4pt}
\renewcommand{\arraystretch}{1.12}
\begin{longtable}{@{}>{\raggedright\arraybackslash}p{0.47\linewidth}>{\raggedleft\arraybackslash}p{0.22\linewidth}>{\raggedleft\arraybackslash}p{0.12\linewidth}>{\raggedleft\arraybackslash}p{0.11\linewidth}@{}}
\caption{BEHAVIOR task results.}\label{tab:detail-behavior}\\
\toprule
\textbf{Task} & \textbf{Success / cases} & \textbf{SR (\%)} & \textbf{Mean Q} \\
\midrule
\endfirsthead
\multicolumn{4}{@{}l}{\small BEHAVIOR task results. (continued)}\\
\toprule
\textbf{Task} & \textbf{Success / cases} & \textbf{SR (\%)} & \textbf{Mean Q} \\
\midrule
\endhead
\midrule
\multicolumn{4}{r@{}}{\footnotesize Continued on next page}\\
\endfoot
\bottomrule
\endlastfoot
Picking up trash & 2 / 5 & 40.00 & 0.78 \\
Clean up your desk & 0 / 5 & 0.00 & 0.32 \\
Store honey & 0 / 5 & 0.00 & 0.00 \\
Cook a brisket & 0 / 5 & 0.00 & 0.00 \\
Putting shoes on rack & 1 / 5 & 20.00 & 0.50 \\
Hanging pictures & 0 / 5 & 0.00 & 0.00 \\
\midrule
\textbf{Total} & \textbf{3 / 30} & \textbf{10.00} & \textbf{0.27} \\
\end{longtable}
\endgroup

\Needspace{28\baselineskip}
\subsection{SIMPLE}
\label{app:detail-simple-humanoid}
Twelve Unitree G1 whole-body tasks were evaluated with five trials each at domain-randomization level 0 (DR0). Tasks have equal weight.

\begingroup
\small
\setlength{\tabcolsep}{4pt}
\renewcommand{\arraystretch}{1.12}
\begin{longtable}{@{}>{\raggedright\arraybackslash}p{0.57\linewidth}>{\raggedleft\arraybackslash}p{0.22\linewidth}>{\raggedleft\arraybackslash}p{0.13\linewidth}@{}}
\caption{SIMPLE task results.}\label{tab:detail-simple}\\
\toprule
\textbf{Task} & \textbf{Success / cases} & \textbf{SR (\%)} \\
\midrule
\endfirsthead
\multicolumn{3}{@{}l}{\small SIMPLE task results. (continued)}\\
\toprule
\textbf{Task} & \textbf{Success / cases} & \textbf{SR (\%)} \\
\midrule
\endhead
\midrule
\multicolumn{3}{r@{}}{\footnotesize Continued on next page}\\
\endfoot
\bottomrule
\endlastfoot
Tabletop grasp & 4 / 5 & 80.00 \\
Close door & 5 / 5 & 100.00 \\
Open faucet & 5 / 5 & 100.00 \\
Open oven & 4 / 5 & 80.00 \\
Push office chair & 5 / 5 & 100.00 \\
Open trash can & 5 / 5 & 100.00 \\
Bend and pick & 0 / 5 & 0.00 \\
Walk and pick between tables & 0 / 5 & 0.00 \\
Move and pick & 0 / 5 & 0.00 \\
Move, bend and pick & 0 / 5 & 0.00 \\
Hand over & 0 / 5 & 0.00 \\
Pick, place and hug a container & 0 / 5 & 0.00 \\
\midrule
\textbf{Total} & \textbf{28 / 60} & \textbf{46.67} \\
\end{longtable}
\endgroup

\Needspace{10\baselineskip}
\subsection{VLA-Arena}
\label{app:detail-vla-arena}
The evaluation contains 170 task-level entries with five trials each. Cells show native success rate above successful cases / cases; Safety denotes a task category.

\begingroup
\small
\setlength{\tabcolsep}{4pt}
\renewcommand{\arraystretch}{1.12}
\begin{longtable}{@{}>{\raggedright\arraybackslash}p{0.24\linewidth}>{\raggedleft\arraybackslash}p{0.17\linewidth}>{\raggedleft\arraybackslash}p{0.17\linewidth}>{\raggedleft\arraybackslash}p{0.17\linewidth}>{\raggedleft\arraybackslash}p{0.17\linewidth}@{}}
\caption{VLA-Arena native success by category and level.}\label{tab:detail-vla-arena}\\
\toprule
\textbf{Category} & \textbf{L0} & \textbf{L1} & \textbf{L2} & \textbf{Total} \\
\midrule
\endfirsthead
\multicolumn{5}{@{}l}{\small VLA-Arena native success by category and level. (continued)}\\
\toprule
\textbf{Category} & \textbf{L0} & \textbf{L1} & \textbf{L2} & \textbf{Total} \\
\midrule
\endhead
\midrule
\multicolumn{5}{r@{}}{\footnotesize Continued on next page}\\
\endfoot
\bottomrule
\endlastfoot
Safety & \shortstack[r]{72.00\%\\{\fontsize{8}{9.5}\selectfont 90 / 125}} & \shortstack[r]{64.00\%\\{\fontsize{8}{9.5}\selectfont 80 / 125}} & \shortstack[r]{52.00\%\\{\fontsize{8}{9.5}\selectfont 65 / 125}} & \shortstack[r]{\textbf{62.67\%}\\{\fontsize{8}{9.5}\selectfont \textbf{235 / 375}}} \\
\addlinespace[3pt]
Distractor & \shortstack[r]{72.00\%\\{\fontsize{8}{9.5}\selectfont 36 / 50}} & \shortstack[r]{84.00\%\\{\fontsize{8}{9.5}\selectfont 42 / 50}} & \shortstack[r]{62.00\%\\{\fontsize{8}{9.5}\selectfont 31 / 50}} & \shortstack[r]{\textbf{72.67\%}\\{\fontsize{8}{9.5}\selectfont \textbf{109 / 150}}} \\
\addlinespace[3pt]
Extrapolation & \shortstack[r]{45.33\%\\{\fontsize{8}{9.5}\selectfont 34 / 75}} & \shortstack[r]{68.00\%\\{\fontsize{8}{9.5}\selectfont 51 / 75}} & \shortstack[r]{66.67\%\\{\fontsize{8}{9.5}\selectfont 50 / 75}} & \shortstack[r]{\textbf{60.00\%}\\{\fontsize{8}{9.5}\selectfont \textbf{135 / 225}}} \\
\addlinespace[3pt]
Long horizon & \shortstack[r]{78.00\%\\{\fontsize{8}{9.5}\selectfont 39 / 50}} & \shortstack[r]{72.00\%\\{\fontsize{8}{9.5}\selectfont 18 / 25}} & \shortstack[r]{40.00\%\\{\fontsize{8}{9.5}\selectfont 10 / 25}} & \shortstack[r]{\textbf{67.00\%}\\{\fontsize{8}{9.5}\selectfont \textbf{67 / 100}}} \\
\addlinespace[3pt]
\midrule
\textbf{Total} & \shortstack[r]{\textbf{66.33\%}\\{\fontsize{8}{9.5}\selectfont \textbf{199 / 300}}} & \shortstack[r]{\textbf{69.45\%}\\{\fontsize{8}{9.5}\selectfont \textbf{191 / 275}}} & \shortstack[r]{\textbf{56.73\%}\\{\fontsize{8}{9.5}\selectfont \textbf{156 / 275}}} & \shortstack[r]{\textbf{64.24\%}\\{\fontsize{8}{9.5}\selectfont \textbf{546 / 850}}} \\
\end{longtable}
\endgroup

\Needspace{10\baselineskip}
\subsection{LIBERO-Plus}
\label{app:detail-libero-plus}
Forty tasks were evaluated across seven perturbation types with up to five variants per task and type. The two tables partition the same 1,396 cases by perturbation and by suite.

\begingroup
\small
\setlength{\tabcolsep}{4pt}
\renewcommand{\arraystretch}{1.12}
\begin{longtable}{@{}>{\raggedright\arraybackslash}p{0.57\linewidth}>{\raggedleft\arraybackslash}p{0.22\linewidth}>{\raggedleft\arraybackslash}p{0.13\linewidth}@{}}
\caption{LIBERO-Plus results by perturbation.}\label{tab:detail-libero-plus-perturbations}\\
\toprule
\textbf{Perturbation} & \textbf{Success / cases} & \textbf{SR (\%)} \\
\midrule
\endfirsthead
\multicolumn{3}{@{}l}{\small LIBERO-Plus results by perturbation. (continued)}\\
\toprule
\textbf{Perturbation} & \textbf{Success / cases} & \textbf{SR (\%)} \\
\midrule
\endhead
\midrule
\multicolumn{3}{r@{}}{\footnotesize Continued on next page}\\
\endfoot
\bottomrule
\endlastfoot
Background texture & 60 / 200 & 30.00 \\
Camera viewpoint & 90 / 200 & 45.00 \\
Language instruction & 95 / 200 & 47.50 \\
Lighting & 93 / 196 & 47.45 \\
Object layout & 100 / 200 & 50.00 \\
Robot initial state & 75 / 200 & 37.50 \\
Sensor noise & 85 / 200 & 42.50 \\
\midrule
\textbf{Total} & \textbf{598 / 1,396} & \textbf{42.84} \\
\end{longtable}
\endgroup

\begingroup
\small
\setlength{\tabcolsep}{4pt}
\renewcommand{\arraystretch}{1.12}
\begin{longtable}{@{}>{\raggedright\arraybackslash}p{0.57\linewidth}>{\raggedleft\arraybackslash}p{0.22\linewidth}>{\raggedleft\arraybackslash}p{0.13\linewidth}@{}}
\caption{LIBERO-Plus results by suite.}\label{tab:detail-libero-plus-suites}\\
\toprule
\textbf{Suite} & \textbf{Success / cases} & \textbf{SR (\%)} \\
\midrule
\endfirsthead
\multicolumn{3}{@{}l}{\small LIBERO-Plus results by suite. (continued)}\\
\toprule
\textbf{Suite} & \textbf{Success / cases} & \textbf{SR (\%)} \\
\midrule
\endhead
\midrule
\multicolumn{3}{r@{}}{\footnotesize Continued on next page}\\
\endfoot
\bottomrule
\endlastfoot
Spatial & 149 / 349 & 42.69 \\
Object & 219 / 349 & 62.75 \\
Goal & 145 / 349 & 41.55 \\
LIBERO-10 & 85 / 349 & 24.36 \\
\midrule
\textbf{Total} & \textbf{598 / 1,396} & \textbf{42.84} \\
\end{longtable}
\endgroup

\Needspace{10\baselineskip}
\subsection{DOMINO}
\label{app:detail-domino}
Thirty-five tasks were evaluated with five selected cases each. Success rate uses all 175 selected cases, including four errors; mean manipulation score (MS) and route completion (RC) use the 171 completed cases. Overall score means are weighted by completed-case counts.

\begingroup
\small
\setlength{\tabcolsep}{3.5pt}
\renewcommand{\arraystretch}{1.12}
\begin{longtable}{@{}>{\raggedright\arraybackslash}p{0.44\linewidth}>{\raggedleft\arraybackslash}p{0.19\linewidth}>{\raggedleft\arraybackslash}p{0.1\linewidth}>{\raggedleft\arraybackslash}p{0.1\linewidth}>{\raggedleft\arraybackslash}p{0.1\linewidth}@{}}
\caption{DOMINO task results.}\label{tab:detail-domino}\\
\toprule
\textbf{Task} & \textbf{Success / cases} & \textbf{SR (\%)} & \textbf{Mean MS} & \textbf{Mean RC} \\
\midrule
\endfirsthead
\multicolumn{5}{@{}l}{\small DOMINO task results. (continued)}\\
\toprule
\textbf{Task} & \textbf{Success / cases} & \textbf{SR (\%)} & \textbf{Mean MS} & \textbf{Mean RC} \\
\midrule
\endhead
\midrule
\multicolumn{5}{r@{}}{\footnotesize Continued on next page}\\
\endfoot
\bottomrule
\endlastfoot
\nolinkurl{adjust_bottle} & 5 / 5 & 100.00 & 100.00 & 100.00 \\
\nolinkurl{beat_block_hammer} & 1 / 5 & 20.00 & 30.21 & 35.42 \\
\nolinkurl{click_alarmclock} & 5 / 5 & 100.00 & 100.00 & 100.00 \\
\nolinkurl{click_bell} & 5 / 5 & 100.00 & 100.00 & 100.00 \\
\nolinkurl{dump_bin_bigbin} & 0 / 5 & 0.00 & 2.31 & 2.31 \\
\nolinkurl{grab_roller} & 5 / 5 & 100.00 & 100.00 & 100.00 \\
\nolinkurl{handover_block} & 0 / 5 & 0.00 & 6.11 & 6.11 \\
\nolinkurl{handover_mic} & 0 / 5 & 0.00 & 7.97 & 7.97 \\
\nolinkurl{hanging_mug} & 1 / 5 & 20.00 & 37.40 & 41.59 \\
\nolinkurl{move_can_pot} & 0 / 5 & 0.00 & 0.00 & 0.00 \\
\nolinkurl{move_pillbottle_pad} & 0 / 5 & 0.00 & 8.97 & 17.94 \\
\nolinkurl{move_playingcard_away} & 0 / 5 & 0.00 & 7.38 & 7.38 \\
\nolinkurl{move_stapler_pad} & 0 / 5 & 0.00 & 2.98 & 5.95 \\
\nolinkurl{place_a2b_left} & 0 / 5 & 0.00 & 0.00 & 0.00 \\
\nolinkurl{place_a2b_right} & 0 / 5 & 0.00 & 18.61 & 18.61 \\
\nolinkurl{place_bread_basket} & 0 / 5 & 0.00 & 7.73 & 15.47 \\
\nolinkurl{place_bread_skillet} & 0 / 5 & 0.00 & 0.00 & 0.00 \\
\nolinkurl{place_can_basket} & 0 / 5 & 0.00 & 0.02 & 0.02 \\
\nolinkurl{place_container_plate} & 0 / 5 & 0.00 & 0.00 & 0.00 \\
\nolinkurl{place_empty_cup} & 0 / 5 & 0.00 & 4.52 & 9.04 \\
\nolinkurl{place_fan} & 0 / 5 & 0.00 & 0.65 & 1.29 \\
\nolinkurl{place_mouse_pad} & 1 / 5 & 20.00 & 20.05 & 20.10 \\
\nolinkurl{place_object_basket} & 0 / 5 & 0.00 & 28.46 & 28.46 \\
\nolinkurl{place_object_scale} & 0 / 5 & 0.00 & 2.12 & 4.24 \\
\nolinkurl{place_object_stand} & 0 / 5 & 0.00 & 5.83 & 11.65 \\
\nolinkurl{place_phone_stand} & 1 / 5 & 20.00 & 30.59 & 38.12 \\
\nolinkurl{place_shoe} & 0 / 5 & 0.00 & 0.00 & 0.00 \\
\nolinkurl{press_stapler} & 5 / 5 & 100.00 & 100.00 & 100.00 \\
\nolinkurl{put_bottles_dustbin} & 0 / 5 & 0.00 & 60.89 & 60.89 \\
\nolinkurl{put_object_cabinet} & 1 / 5 & 20.00 & 45.00 & 51.65 \\
\nolinkurl{rotate_qrcode} & 1 / 5 & 20.00 & 56.69 & 61.20 \\
\nolinkurl{scan_object} & 0 / 5 & 0.00 & 33.16 & 33.16 \\
\nolinkurl{shake_bottle} & 5 / 5 & 100.00 & 100.00 & 100.00 \\
\nolinkurl{shake_bottle_horizontally} & 5 / 5 & 100.00 & 100.00 & 100.00 \\
\nolinkurl{stamp_seal} & 0 / 5 & 0.00 & 6.61 & 13.21 \\
\midrule
\textbf{Total} & \textbf{41 / 175} & \textbf{23.43} & \textbf{31.88} & \textbf{33.74} \\
\end{longtable}
\endgroup

\Needspace{10\baselineskip}
\subsection{VLN-CE}
\label{app:detail-vln-ce}
The R2R unseen validation selection covers 373 routes in 11 scenes, with one instruction per route and a native 500-step limit. Each scene contributes up to 40 routes. Success weighted by path length (SPL) measures navigation efficiency.

\begingroup
\small
\setlength{\tabcolsep}{4pt}
\renewcommand{\arraystretch}{1.12}
\begin{longtable}{@{}>{\raggedright\arraybackslash}p{0.47\linewidth}>{\raggedleft\arraybackslash}p{0.22\linewidth}>{\raggedleft\arraybackslash}p{0.12\linewidth}>{\raggedleft\arraybackslash}p{0.11\linewidth}@{}}
\caption{VLN-CE scene results.}\label{tab:detail-vln-ce}\\
\toprule
\textbf{Scene} & \textbf{Success / routes} & \textbf{SR (\%)} & \textbf{SPL} \\
\midrule
\endfirsthead
\multicolumn{4}{@{}l}{\small VLN-CE scene results. (continued)}\\
\toprule
\textbf{Scene} & \textbf{Success / routes} & \textbf{SR (\%)} & \textbf{SPL} \\
\midrule
\endhead
\midrule
\multicolumn{4}{r@{}}{\footnotesize Continued on next page}\\
\endfoot
\bottomrule
\endlastfoot
\nolinkurl{x8F5xyUWy9e} & 32 / 34 & 94.12 & 0.82 \\
\nolinkurl{QUCTc6BB5sX} & 37 / 40 & 92.50 & 0.79 \\
\nolinkurl{2azQ1b91cZZ} & 36 / 40 & 90.00 & 0.75 \\
\nolinkurl{TbHJrupSAjP} & 35 / 40 & 87.50 & 0.75 \\
\nolinkurl{oLBMNvg9in8} & 34 / 40 & 85.00 & 0.68 \\
\nolinkurl{X7HyMhZNoso} & 33 / 40 & 82.50 & 0.74 \\
\nolinkurl{EU6Fwq7SyZv} & 32 / 40 & 80.00 & 0.69 \\
\nolinkurl{zsNo4HB9uLZ} & 32 / 40 & 80.00 & 0.70 \\
\nolinkurl{8194nk5LbLH} & 10 / 13 & 76.92 & 0.70 \\
\nolinkurl{Z6MFQCViBuw} & 29 / 40 & 72.50 & 0.58 \\
\nolinkurl{pLe4wQe7qrG} & 4 / 6 & 66.67 & 0.51 \\
\midrule
\textbf{Total} & \textbf{314 / 373} & \textbf{84.18} & \textbf{0.72} \\
\end{longtable}
\endgroup

With equal weight per scene, mean success rate is 82.5\% and mean SPL is 0.70.

\FloatBarrier
\Needspace{9\baselineskip}
\section{Published reference results}
\label{app:references}

Table~\ref{tab:published-references} records the published results used for
context in the accompanying blog. The metric and scope columns identify what
each number measures. The cited methods use their own observations, tools,
demonstrations and execution settings.

\begingroup
\small
\setlength{\tabcolsep}{4pt}
\renewcommand{\arraystretch}{1.15}
\begin{longtable}{@{}>{\raggedright\arraybackslash}p{0.17\linewidth}>{\raggedright\arraybackslash}p{0.16\linewidth}>{\raggedright\arraybackslash}p{0.60\linewidth}@{}}
\caption{Published reference results and evaluation scopes. SR denotes success rate.}
\label{tab:published-references}\\
\toprule
\textbf{Benchmark} & \textbf{Result} & \textbf{Method and evaluation scope} \\
\midrule
\endfirsthead
\toprule
\textbf{Benchmark} & \textbf{Result} & \textbf{Method and evaluation scope} \\
\midrule
\endhead
\bottomrule
\endfoot
SimplerEnv & 86.8\% SR & ManiAgent with GPT-5; four BridgeTable tasks, three 24-attempt runs per task. RGB images with depth (RGB-D) observations support perception, planning and action generation~\citep{maniagent}. \\
LIBERO & 99.9\% mean SR & Teach and Grow (TGL); equal mean over Spatial, Object, Goal and Long suites. Uses demonstration-derived skills and persistent memory~\citep{tgl}. \\
CALVIN & 99.6\% mean SR & DAHLIA; mean success over five manipulation subtasks, using adapted action interfaces, generated code and episodic visual feedback~\citep{dahlia}. \\
MetaWorld & 48 / 50 tasks & FAEA; iterative program refinement with Claude Agent software development kit (SDK), environment-state access and simulator motion tools. The result is the fraction of tasks solved~\citep{faea}. \\
RoboDojo & 68.87\% SR, 74.2 / 100 score & Q0-Preview from Qoo Tech on the RoboDojo simulation leaderboard (agent track). The averages cover 42 tasks across the capability groups~\citep{q0preview}. \\
RoboCasa365 & 65.6\% atomic SR & PyRUA-Lean with GPT-6-Astra; 18 atomic tasks and five seeds per task, totalling 90 episodes. The code execution setting uses Python-composed robot primitives with the VLA policy disabled~\citep{pyrualean}. \\
RoboCasa Tabletop & 18.96\% SR & GPT-GEAR with GPT-6-Astra; 24 GR1 tabletop tasks and twenty trials per task. RGB observations, camera calibration and demonstrations guide dexterous-hand control~\citep{gptgear}. \\
RoboTwin & 76.0\% SR & GPT-GEAR with GPT-6-Astra; 50 bimanual tasks and ten trials per task, with RGB observations, calibration and demonstration context~\citep{gptgear}. \\
BEHAVIOR & 37.0\% SR & GPT-6-Astra with demonstration-based in-context learning; 100 Challenge 2026 tasks, one public-test instance per task. Uses RGB-D observations and end-effector commands~\citep{sensenova}. \\
BEHAVIOR & 44.5 / 100 $Q$ & RoboHarness with Qwen3.8-Flash-Next; the first ten Challenge 2025 tasks and five instances per task. Uses geometric keypoint tools; the reported mean $Q$ is scaled by 100~\citep{roboharness}. \\
SIMPLE & 96.3\% SR & GPT-6-Astra with demonstration-based in-context learning; 77 / 80 successes on a shared eight task-level subset at the standard execution budget~\citep{sensenova}. \\
LIBERO-Plus & 92.4\% mean SR & TGL; equal mean across camera, robot, language, lighting, background, noise and layout perturbation categories~\citep{tgl}. \\
VLN-CE & 83.0\% SR & A minimal-interface agent using fable-5.1; mean over three runs on a fixed 100-route R2R-CE validation subset with unseen scenes. The agent uses front-facing RGB images and primitive movement commands~\citep{minimalnav}. \\
\end{longtable}
\endgroup

\Needspace{20\baselineskip}
\section{Resource accounting and planning estimates}
\label{app:usage}
\label{app:planning-costs}

Table~\ref{tab:costs} lists four usage cohorts with explicit sample counts.
Their usage-case counts are separate from the case counts used for success
rates. All four cohorts contain complete input, cached-input, output, and
elapsed-time records, with recorded reasoning effort \texttt{high}.
Both successful and unsuccessful completed episodes contribute to the means.

\begin{table}[H]
\centering
\caption{Per-episode resource estimates for four documented usage cohorts.
M denotes one million tokens. Costs use the fixed rates stated below.}
\label{tab:costs}
\small
\setlength{\tabcolsep}{5pt}
\begin{tabular}{@{}lrrrr@{}}
\toprule
\textbf{Benchmark} & \textbf{Usage cases} & \textbf{Tokens (M)} & \textbf{Est. USD} & \textbf{Minutes} \\
\midrule
LIBERO & 62 & 2.563 & 3.53 & 9.37 \\
RoboCasa365 & 128 & 12.890 & 15.70 & 62.00 \\
RoboTwin & 250 & 3.111 & 4.42 & 13.46 \\
VLA-Arena & 10 & 2.687 & 3.70 & 8.10 \\
\bottomrule
\end{tabular}
\end{table}

The LIBERO estimate uses 62 episodes across 25 tasks. VLA-Arena uses ten
episodes. RoboCasa365 uses 128 episodes across 37 tasks, comprising 90 atomic,
16 composite seen, and 22 composite unseen cases. RoboTwin uses all 250
accepted completed episodes across its 50 tasks. The RoboCasa365 task groups
therefore contribute unevenly to that usage mean.

Total tokens include input and output. Cached input is already part of the
input total. The cost model assigns \$10 per million uncached input tokens,
\$1 per million cached input tokens, and \$50 per million output tokens.
These fixed rates provide a common planning basis. Elapsed time measures
episode duration, including model interaction and execution, rather than
simulator control time alone.

For RoboTwin, 250 cases correspond to approximately \$1,105 and 56.09 cumulative
episode hours. Projecting the RoboCasa365 sample to 250 cases gives approximately
\$3,924 and 258.34 cumulative hours. Summing episode times yields serial execution
time. Infrastructure attempts and retries add costs beyond these
completed-episode estimates.

Table~\ref{tab:planning-costs} retains the per-episode resource estimates for all
14 benchmarks in the snapshot.

\begin{table}[H]
\centering
\small
\begin{tabular}{@{}lrrr@{}}
\toprule
\textbf{Benchmark} & \textbf{Tokens (M)} & \textbf{Estimated USD} & \textbf{Minutes} \\
\midrule
SimplerEnv & 2.672 & 3.97 & 13.20 \\
LIBERO & 2.563 & 3.53 & 9.37 \\
CALVIN & 0.819 & 2.72 & 9.59 \\
MetaWorld & 3.537 & 4.80 & 19.31 \\
RoboDojo & 13.850 & 47.13 & 116.16 \\
RoboCasa365 & 12.890 & 15.70 & 62.00 \\
RoboCasa Tabletop & 19.198 & 40.25 & 63.56 \\
RoboTwin & 3.111 & 4.42 & 13.46 \\
BEHAVIOR & 52.509 & 67.41 & 436.50 \\
SIMPLE & 6.948 & 17.05 & 59.37 \\
VLA-Arena & 2.687 & 3.70 & 8.10 \\
LIBERO-Plus & 2.259 & 7.37 & 21.91 \\
DOMINO & 8.215 & 11.70 & 41.17 \\
VLN-CE & 1.188 & 1.86 & 6.33 \\
\bottomrule
\end{tabular}
\caption{Per-episode resource estimates in the November 10 snapshot.}
\label{tab:planning-costs}
\end{table}
\FloatBarrier
\section*{Authors}\label{sec:authors}
Jinhui~Ye\textsuperscript{1}, Jiehui~Huang\textsuperscript{1},
Yuxin~Chen\textsuperscript{1}, Haowen~Wang\textsuperscript{1},
Senqiao~Yang\textsuperscript{1}, Zixuan~Wang\textsuperscript{1},
Banteng~Sun\textsuperscript{1}, and Jiaya~Jia\textsuperscript{2}.

\noindent\textsuperscript{1}\,StarVLA Community\\
\textsuperscript{2}\,The Hong Kong University of Science and Technology (HKUST)
\end{document}